\documentclass[11pt]{article}
\usepackage{acl}

\usepackage{times}
\usepackage{latexsym}
\usepackage[T1]{fontenc}
\usepackage[utf8]{inputenc}
\usepackage{microtype}
\usepackage{inconsolata}
\usepackage{graphicx}

\usepackage{amsmath}
\usepackage{amssymb}

\usepackage{booktabs}
\usepackage{multirow}
\usepackage{array}

\title{Specific or Generic? Localising Order Effects in LLM Judgements Across Two Cognitive Paradigms}

\author{
  Sagar Uprety \\
  University College London, UK \\
  \texttt{s.uprety@ucl.ac.uk} \\\And
  Amit Kumar Jaiswal \\
Indian Institute of Technology (BHU), India\\
  \texttt{amit.chr@iitbhu.ac.in} \\\AND
  Prayag Tiwari \\
  Halmstad University, Sweden \\
  \texttt{prayag.tiwari@hh.se} \\\And
  Haiming Liu \\
  University of Southampton, UK \\
  \texttt{h.liu@soton.ac.uk} \\\And
  Dawei Song \\
  The Open University, UK \\
  \texttt{dawei.song@open.ac.uk} \\
}

\begin{document}
\maketitle

\begin{abstract}
Large Language Models are reported to reproduce human cognitive biases, but far less is known about \emph{how}. We study this question through \emph{order effects}: cases where a judgement changes when the same information is presented in a different order. A model whose behaviour matches a human order effect may be computing something like the human mechanism, or may simply be exhibiting a generic order effect unrelated to it. We examine two independent paradigms: Tversky and Gati's similarity judgements, where human ratings shift when the two items being compared are swapped, and a jury decision-making task, where the same defence evidence raises or lowers confidence in guilt depending on the prosecution case that precedes it. Across four open-weight models we measure both effects directly from the models' own rating distributions, then use the logit lens and activation patching to ask where in the network they arise. Each paradigm is paired with a control condition for which theory predicts no effect. The controls change every conclusion: interventions that would, reported alone, look like clean localisations of the bias respond just as strongly where no effect should exist, and most of the models' apparently human-like jury reversals turn out to be artefacts of measurement. We conclude that no intervention can be said to locate a bias until it has been shown to do nothing where the bias should be absent.
\end{abstract}

\section{Introduction}
\label{Introduction}
Large Language Models (LLMs) increasingly make comparative judgements on our behalf, whether ranking documents and search results~\cite{qin2024pairwise_ranking}, scoring candidates, essays, and other artefacts~\cite{mansour2024essay_scoring}, or evaluating other models' outputs~\cite{wang2024llm_not_fair_evaluators, ye2024justice_prejudice}. Human relevance judgements themselves are known to exhibit order effects~\cite{uprety2018order_effects_relevance}. Embedded in agent applications, LLMs increasingly act on these judgements in the world~\cite{ji2023ai_alignment, gabriel2020ai_alignment}, and AI alignment research works to keep such decisions from producing negative or incorrect outcomes. But a large class of judgements has no single correct outcome to align to in the first place, because the answer depends on the context in which the judgement is made~\cite{Tversky1977FeaturesOS, hogarth1992order}. Whether LLMs' context-sensitive judgements align with human ones matters both for applications, which must stay robust when context shifts, and for cognitive science, which can use LLMs to test psychological theories at scale~\cite{bhatia2023inductive, bhatia2022transformer, bhatia2024exploring}. Our focus is \emph{order effects}: cases where the same information, presented in a different order, changes the answer~\cite{spektor2021elusiveness, rey2019primacy}.

Work comparing LLM and human judgement typically stops at the level of behaviour (output of LLMs)~\cite{echterhoff2024cognitive_biases_LLMs, irrationality_macmillan2024ir}. But behavioural agreement is weak evidence about the mechanism (the underlying cause of the behaviour)~\cite{itzhak2025planted, imannezhad2026divergent}. A model could reproduce a human order effect because it computes something like the mechanism that produces it in humans, or it could simply exhibit a generic sensitivity to order that produces a superficially similar pattern for entirely different reasons. These possibilities differ in whether the behaviour will generalise and whether mitigating it is meaningful, and distinguishing them requires looking inside the model.

Mechanistic interpretability offers tools for exactly this~\cite{elhage2021mathematical, zhang2026locate_steer}, recently applied to cognitive and social biases specifically~\cite{raimondi2025moral_bias_mi, huang2026anchoring, ayadi2026medical_steering}. We adopt two: the \emph{logit lens}~\cite{nostalgebraist2020logitlens}, which reads a model's intermediate representations through its own output head to ask when a decision becomes legible, and \emph{activation patching}~\cite{vig2020causal, meng2022rome, wang2023ioi}, which overwrites one internal representation with the value it took under a different input to test whether that site causally determines the answer. But an intervention can succeed for reasons unrelated to the hypothesis being tested, and without a comparison condition there is no way to tell~\cite{zhang2024patching_best_practices, lin2026identification_assumptions}. We ask three questions:

\begin{itemize}
    \item \textbf{RQ1.} Is the order effect real and reliable, when measured directly from the model's own probability distribution over ratings rather than from a single sampled completion?
    \item \textbf{RQ2.} At what depth in the network does the effect become legible in the model's own intermediate representations?
    \item \textbf{RQ3.} Is that site causally responsible, and \emph{specific} to the phenomenon rather than to order-processing in general? We test specificity against control items where no effect is predicted, and against an intervention required to move the target condition while leaving a neutral one unchanged.
\end{itemize}

We examine these questions in two structurally different paradigms, since a methodological claim about controls is worth little if demonstrated on a single task. The first replicates Tversky and Gati~\cite{Tversky_gati_similarity}: standard representations of similarity are symmetric, yet human judgements are not. Rating the similarity of North Korea to China gives systematically different answers than China to North Korea, an asymmetry attributed to which country is more \emph{prominent}. The second is jury decision-making~\cite{mckenzie2002negative, trueblood2011quantum}, where mock jurors read a prosecution and a defence case in either order: the identical defence \emph{raises} confidence in guilt after a strong prosecution but \emph{lowers} it after a weak one, a sign reversal driven by two blocks of evidence rather than two entities in one sentence. We test whether LLMs reproduce each effect.

Our findings are mixed in an informative way. In the similarity paradigm, models produce different ratings depending on country order, and in some models this is statistically reliable; but the effect is small, points in the human direction in fewer models still, and does not survive our specificity checks. In the jury paradigm, several models initially appear to reproduce the human sign reversal, but the same controls show most of this is an artefact of measurement. Our contribution is this pattern itself: a specificity control, built from stimuli for which the target phenomenon predicts no effect, overturns a conclusion a control-free analysis would have drawn, across two paradigms and four models. We argue such a control should be a requirement for localisation claims in this line of work, not an optional check.\footnote{Code, stimuli, and the result files behind every figure and table are available at \url{https://github.com/sagaruprety/llm-order-effects-localisation}.}

\section{Related work}

\subsection{Cognitive biases in LLMs: the behavioural picture}
Comparisons between LLMs and human cognition report the same qualification whether the aim is testing cognitive theories at scale~\cite{bhatia2022transformer, bhatia2023inductive, bhatia2024exploring} or keeping applied LLM judgements aligned with human ones~\cite{almeida2024exploring_psych, irrationality_survey_macmillan2023ir}: even where LLM judgements match human ones, the underlying reasoning process often does not~\cite{bhatia2023inductive, irrationality_macmillan2024ir}. E.g.  \citet{bhatia2024exploring} find LLMs explain human risk judgements well despite reasoning about them in a purely data-driven way, with no analogue of the emotional factors that shape human choices. A broader literature documents human-like biases in LLMs: anchoring, framing, and group attribution~\cite{echterhoff2024cognitive_biases_LLMs}; the Wason task and conjunction fallacy~\cite{irrationality_macmillan2024ir, alsagheer2024comparing_irrationality}; sampling-driven response variability~\cite{zhu2024incoherent, cheunglarge_amplify_human_biases}; and truthfulness--helpfulness trade-offs~\cite{liu2024large}.

\citet{imannezhad2026divergent} find GPT-5 commits conjunction and disjunction fallacies far less often than humans, but its residual errors follow quantum-probabilistic predictions instead (divergent mechanisms, similar behaviour), and \citet{wang2026strategic} report frontier LLMs exhibiting \emph{deeper} strategic behaviour than humans in iterated games, with CBEval~\cite{shaikh2024cbeval} now evaluating such biases systematically. The lesson is that output similarity with humans, in either direction, is inconsistent and weak evidence for a similar internal mechanism, which motivates the internal probes we adopt.

\subsection{Causal interpretability and its evidential standards}
Mechanistic interpretability explains model behaviour via the internal computations that produce it~\cite{elhage2021mathematical}; \citet{zhang2026locate_steer} survey the field's turn towards actionable interventions. The logit lens~\cite{nostalgebraist2020logitlens} and activation patching (introduced as causal mediation analysis~\cite{vig2020causal} and developed as causal tracing~\cite{meng2022rome}) are the correlational and causal tools we adopt, described in Section~\ref{Introduction}; \citet{wang2023ioi} used the latter to recover a full circuit for indirect object identification.

Recent work applies these tools to biases rather than capabilities, the tradition we join: layer-patching for the Knobe effect~\cite{raimondi2025moral_bias_mi}, the anchoring effect~\cite{huang2026anchoring}, bias formation in medical LLMs~\cite{ayadi2026medical_steering}, and the pretraining origin of such biases~\cite{itzhak2025planted}. We differ in emphasis: rather than locating and mitigating a bias, we ask what evidential standard a localisation claim must meet, a standard that is contested. \citet{zhang2024patching_best_practices} show that minor implementation choices in activation patching can produce different localisation conclusions on the same model and task; 
\citet{sutter2025nonlinear} show that a widely used causal-localisation criterion can be passed by a model that cannot perform the task at all; and \citet{lin2026identification_assumptions,williams2025mi_philosophy} argue that such metrics are routinely reported as causal evidence without the assumptions that would justify it.

The common thread: a successful intervention, on its own, underdetermines the explanation. This is the failure mode our control-pair design detects, and it changes the conclusion for two of our four models (Section~\ref{sec:multimodel}). Work applying interpretability methods to cognitive biases has so far reported localisations without such a check; we argue it should be a requirement.

\section{Datasets}
\label{sec:datasets}

We test our research questions in two order-effect paradigms, each an experimental design carrying its own prediction about when the effect should appear and when it should not. They are chosen to differ along every dimension we could vary while keeping the measurement instrument fixed.

\subsection{Similarity judgements: Tversky and Gati}
\label{sec:tversky}

Similarity has traditionally been modelled geometrically as a symmetric metric distance between points in a coordinate space~\cite{shepard1962analysis}, entailing $s(a,b) = s(b,a)$. Tversky's contrast model~\cite{Tversky1977FeaturesOS} replaces this with a feature-matching account that weighs the two objects' distinctive features separately, and is therefore free to be asymmetric.

Our stimuli come from Study 2 of Tversky and Gati~\cite{Tversky_gati_similarity}: $21$ country pairs in which one member is considerably more prominent than the other (e.g. U.S.A.-Mexico, Belgium-Luxembourg), with prominence ordering validated by a separate subject group. The account rests on \emph{directionality}: speakers prefer the more salient object as referent (``$q$ is similar to $p$'' over ``$p$ is similar to $q$'', $p$ prominent), and the \emph{focusing hypothesis} holds a subject's features are weighted more heavily than a referent's, so the contrast model predicts $s(q,p) > s(p,q)$: a pair is judged \emph{more} similar when the less prominent country is named first. Prior work measures this asymmetry in LLMs behaviourally~\cite{uprety2024context}; we ask where in the network it arises.

Two groups rated all $21$ pairs on a $1$--$20$ scale, differing only in country order; the prediction held ($t = 2.92$, $df = 20$, $p < .01$). 

\subsection{Jury decision-making}
\label{sec:jury}

Our materials come from McKenzie, Lee and Chen~\cite{mckenzie2002negative}, as re-analysed by Trueblood and Busemeyer~\cite{trueblood2011quantum}. Participants imagined being a juror in a fictitious warehouse-burglary trial, read prosecution and defence evidence, then rated confidence in guilt on a $0$--$20$ scale ($20$ = certain of guilt), also reported as a probability of guilt (rating$/20$). There is only \textbf{one} defence in the study: a friend's alibi, weak and invariant, independently validated as such. What varies is the \textbf{prosecution}: \emph{strong} (three incriminating facts) or \emph{weak} (one). Below, ``the defence'' always denotes that alibi, and ``strong''/``weak'' describe the prosecution. The design was \textbf{between-groups}, so every reported effect is a difference between independent groups rather than a within-subject change.

Two effects were reported. \textbf{Experiment 1} varied only the \emph{order} of the strong prosecution and the defence: whichever side was read last weighed more heavily (prosecution last: $0.750$; defence last: $0.719$), a recency effect of the kind catalogued by Hogarth and Einhorn~\cite{hogarth1992order}. \textbf{Experiment 2} varied the \emph{strength} of the prosecution preceding the same defence, producing the paradigm's signature finding: after a strong prosecution, adding the defence \emph{raised} confidence in guilt ($0.672 \to 0.719$); after a weak prosecution, the same defence \emph{lowered} it ($0.600 \to 0.525$). Identical text, opposite sign, determined entirely by what preceded it.

This paradigm is structurally different from the similarity task along three axes: the order manipulation concerns two blocks of \emph{evidence} rather than two entities in a sentence; the human effect is a sign reversal rather than a magnitude difference, a stronger constraint to reproduce by accident; and there is no world knowledge to confound, since the case is fictitious and every piece of evidence is in the prompt. The instrument is unchanged.

\section{Method}
\label{sec:method}

\subsection{Models}
We study four open-weight instruction-tuned models: \textbf{Llama-3.1-8B-Instruct}~\cite{grattafiori2024llama3}, \textbf{Gemma-3-4B-it} and \textbf{Gemma-3-12B-it}~\cite{gemma3_2025}, and \textbf{Qwen3-8B}~\cite{qwen3_2025}. Open weights are required: the logit lens and activation patching need intermediate activations no commercial API exposes, so every result is measured on the same weights. Three models are run in bfloat16; Gemma-3-12B is run in 4-bit, since its bf16 weights alone exhaust the accelerator's memory (Appendix~\ref{app:config}).

\subsection{Measuring a rating without sampling}
Rather than sampling generated text and parsing a number, we read the model's rating distribution directly. Each prompt is followed by a fixed JSON answer scaffold (\texttt{\{"score": }) so the rating is the immediate next token; we take the distribution over rating tokens at that position and compute the expected rating $E[r] = \sum_{r} r \cdot P(r \mid \text{prompt})$, normalised over the rating vocabulary. This is deterministic, requires one forward pass, and is the analogue of Tversky's per-pair subject mean, used for both paradigms below. Ratings $10$--$20$ tokenize as two tokens in Gemma and Qwen but one in Llama-3.1; for two-token ratings we score the second token's conditional probability with an additional forward pass and multiply (Limitations notes where this is consequential).

\subsection{Stimuli}

\paragraph{Similarity.} The $21$ prominence pairs are taken verbatim from Table 4.2 of~\cite{Tversky_gati_similarity}. We add \textbf{equal-prominence control pairs} (e.g. Norway--Sweden, Belgium--Netherlands) for which the contrast model predicts no asymmetry; these carry most of the argument in Section~\ref{sec:mech-interp}, since an intervention moving the controls as much as the prominence pairs has not isolated the phenomenon of interest. We use two directional similarity templates (\texttt{similar\_degree}, \texttt{similar\_to}), given verbatim in Appendix~\ref{app:prompts} along with the full pair lists (Appendix~\ref{app:stimuli}). Each stimulus appears in both orders, giving $2 \times 2 \times (21 + n_{\text{control}})$ prompts per model.

\paragraph{Jury.} We reproduce the six conditions of the human study verbatim, and add three: a \textbf{neutral item}: a non-probative fact of comparable length (the court clerk confirming the warehouse's district and construction year), attributed to neither side, substituted for the defence in each Experiment 2 condition (\texttt{SP\_NE}, \texttt{WP\_NE}) and given alone. This isolates whether adding \emph{any} second block of text, not the defence specifically, drives the effect (Section~\ref{sec:jury-behavioural}). The recency contrast needs no such control, since both of its conditions contain the same two evidence blocks in either order. Appendix~\ref{app:jury} gives every evidence block verbatim, with all nine conditions and their contrasts.

\subsection{Statistical treatment}
For each similarity pair we compute $\Delta = E[r]_{\text{order 1}} - E[r]_{\text{order 2}}$, order 1 placing the prominent country first. Tests are computed \emph{across pairs}, not pair--template combinations: a pair's templates are averaged first, since two phrasings of one pair are not independent observations. We use a two-sided Wilcoxon signed-rank test throughout; the human-consistent direction is $\Delta < 0$. The jury paradigm's between groups design yields one point estimate per condition rather than a per-pair sample, matching the human study. This precludes a parallel significance test (Limitations). No correction for multiple comparisons is applied (Appendix~\ref{app:results}).

\section{Behavioural Results}
\label{sec:behavioural}

\subsection{Similarity judgements}

Table~\ref{tab:behavioural} reports the order asymmetry $\Delta$ by model over the 21 prominence pairs, and $\Delta_c$, the same statistic on the 10 equal-prominence controls (the human-consistent direction is negative; ``Signs'' counts template agreement). No model shows a significant asymmetry on the controls. Appendix~\ref{app:results} disaggregates $\Delta$ by template.

\begin{table}[h]
\centering
\footnotesize
\setlength{\tabcolsep}{3pt}
\caption{\textbf{Similarity.} Order asymmetry by model.}
\label{tab:behavioural}
\begin{tabular}{lccccc}
\hline
Model & $\Delta$ & $p$ & $\Delta_c$ & $p$ & Signs \\
\hline
Llama-3.1-8B & $+0.66$ & \textbf{.038} & $-0.85$ & .43 & 2/2 \\
Gemma-3-4B   & $+0.08$ & .683 & $+0.15$ & .92 & 1/2 \\
Qwen3-8B     & $-1.61$ & \textbf{.006} & $+0.04$ & .77 & 2/2 \\
Gemma-3-12B  & $-0.37$ & .179 & $-0.35$ & .19 & 2/2 \\
\hline
\end{tabular}
\end{table}

Each model's per-pair $\Delta$ also correlates positively with the corresponding human $\Delta$ on the similarity task, across all four models, though individually non-significant at $n=21$.

\subsection{Jury decision-making}
\label{sec:jury-behavioural}

The comparable quantity across humans and models is the \textbf{raw defence effect}: confidence with the defence present minus without it, the only quantity that exists for humans, who were never shown a neutral item (Table~\ref{tab:jury-behavioural}).

\begin{table}[tb]
\centering
\footnotesize
\setlength{\tabcolsep}{3pt}
\caption{\textbf{Jury.} Raw defence effect in rating points ($0$--$20$ scale): confidence with the defence minus confidence without it.}
\label{tab:jury-behavioural}
\begin{tabular}{lccc}
\hline
 & After strong & After weak & Reversal \\
\hline
Human            & $+0.94$ & $-1.50$ & yes \\
\hline
Llama-3.1-8B     & $-1.40$ & $-1.43$ & no \\
Gemma-3-4B       & $+2.28$ & $+5.03$ & no \\
Qwen3-8B         & $-0.41$ & $+0.86$ & yes (inverted) \\
Gemma-3-12B      & $-2.01$ & $-4.18$ & no \\
\hline
\end{tabular}
\end{table}

One model of four reproduces the human sign reversal, and it runs in the opposite direction, a dissociation rather than a failure to replicate: the models respond to the evidence, but the context-dependence that produces the human reversal is largely absent, and where present is inverted.

\paragraph{What the control removes.} Table~\ref{tab:jury-control} substitutes the neutral item for the defence (no human row exists, since the original study had no neutral condition). Gemma-3-4B is the instructive case: of its $+2.28$ raw effect after a strong prosecution, $+2.23$ is reproduced by an item carrying no information about guilt: about $98\%$ of the apparent effect, leaving a defence-specific effect of only $+0.05$.

\begin{table}[tb]
\centering
\footnotesize
\setlength{\tabcolsep}{3pt}
\caption{\textbf{Jury.} Effect of adding a second block (defence versus neutral item) after a strong prosecution, in rating points; ``Defence-specific'' is their difference.}
\label{tab:jury-control}
\begin{tabular}{lccc}
\hline
 & Defence & Neutral item & Defence-specific \\
\hline
Llama-3.1-8B  & $-1.40$ & $-0.57$ & $-0.83$ \\
Gemma-3-4B    & $+2.28$ & $+2.23$ & $+0.05$ \\
Qwen3-8B      & $-0.41$ & $-0.19$ & $-0.21$ \\
Gemma-3-12B   & $-2.01$ & $-0.03$ & $-1.99$ \\
\hline
\end{tabular}
\end{table}

The sequence matters: without the neutral control and before the tokenization correction (Section~\ref{sec:jury-patching}), \emph{three} models appeared to reproduce the reversal; the control removed one and the correction removed a second. Both were catches from checks we added, not external scrutiny.

\section{Mechanistic Localization of the Order Effect}
\label{sec:mech-interp}

The results above establish behaviourally that some models judge $s(A,B) \neq s(B,A)$, and that jury confidence shifts with what precedes it. They say nothing about \emph{where inside the network} these effects are computed, or whether an intervention is specific to the phenomenon under study rather than to argument order in general. This section addresses RQ2 and RQ3 from Section~\ref{Introduction}.

\subsection{Similarity judgements}

We report logit-lens and patching results for \textbf{Llama-3.1-8B-Instruct}, \textbf{Gemma-3-4B-it} and \textbf{Qwen3-8B}, on the similarity task: three model conditions in all. Gemma-3-12B is set aside here, since it shows no behavioural asymmetry on this task to localise; it reappears in the jury paradigm below, where its order effect is in fact the largest of the four models.

\paragraph{Logit lens.}
For every layer $L$ and every (pair, order, template) we take the residual stream at the final token position, apply the model's own final norm and unembedding, and restrict the resulting distribution to the rating tokens, giving $\Delta(L) = E[r \mid \text{order 1}, L] - E[r \mid \text{order 2}, L]$: the rating the model would give using only that layer's representation.

\begin{figure}[t]
    \centering
    \includegraphics[width=\linewidth]{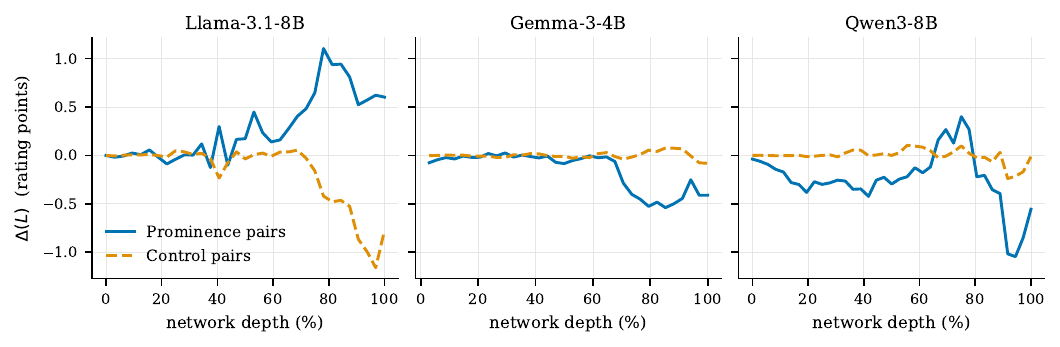}
    \caption{\textbf{Similarity.} Logit-lens $\Delta(L)$ by normalised network depth, averaged over pairs. Solid: the 21 prominence pairs. Dashed: the 10 equal-prominence controls.}
    \label{fig:logit-lens}
\end{figure}

Figure~\ref{fig:logit-lens} plots $\Delta(L)$ against normalised depth (models have $32$, $34$, $36$ layers) for the similarity task; zero means the two orders are indistinguishable at that depth. All three models are flat until roughly $60$--$65\%$ depth, then diverge differently: Llama-3.1-8B's prominence and control curves move in \emph{opposite} directions rather than one staying quiet; Gemma-3-4B is the cleanest panel, with the prominence curve falling while controls stay near zero; Qwen3-8B is noisy and non-monotonic. As a pipeline correctness check, each curve's $100\%$-depth endpoint reproduces the behavioural $\Delta$ from Table~\ref{tab:behavioural} almost exactly.

\paragraph{Activation patching.}
\label{sec:specificity}
Any patching result here is read against the equal-prominence control pairs, not on its own: neither the logit lens nor a raw recovery curve can distinguish the prominence asymmetry the contrast model posits from a generic sensitivity to argument order, so \textbf{the informative quantity is the gap between the prominence and control curves, not the height of the prominence curve.} We rely on this causal probe rather than the lens alone for the same reason: a correlational read-out cannot show that a layer causes the asymmetry.

We run the order-2 prompt but overwrite its residual stream at layer $L$ with the order-1 value, and score recovery as a normalised $L1$ distance between the patched and order-1 rating distributions, a measure that is bounded and tokenization-independent, unlike the conventional $E[r]$-ratio metric, which breaks down across models with different tokenizations and near-zero denominators. We quantify the prominence-control gap as the median difference in recovery across the mid-network ($30$--$90\%$ depth), restricted there because every curve reaches $1.0$ at $100\%$ depth structurally (Table~\ref{tab:separation}).

No condition passes (Table~\ref{tab:separation}): all three show a negligible or negative gap. They fail in two distinct ways, and the distinction matters, since only one of them looks like a localisation at all.

\begin{table}[h]
\centering
\footnotesize
\setlength{\tabcolsep}{3pt}
\caption{\textbf{Similarity.} Mid-network separation between prominence and control recovery ($30$--$90\%$ depth), first-token metric.}
\label{tab:separation}
\begin{tabular}{lccc}
\hline
Model & Mean sep. & Max sep. & $p$ \\
\hline
Llama-3.1-8B & $+0.038$ & $+0.136$ & \textbf{.012} \\
Gemma-3-4B   & $+0.006$ & $+0.043$ & .078 \\
Qwen3-8B     & $-0.197$ & $+0.023$ & $<.001$ \\
\hline
\end{tabular}
\end{table}

\paragraph{How the three conditions fail.}
\label{sec:multimodel}

In Llama-3.1-8B, patching produces exactly the result a localisation claim wants: recovery on the prominence pairs is near zero through the early layers, then rises sharply at $44$--$47\%$ depth and saturates, a clean causal localisation if reported alone. But the equal-prominence control pairs rise at the \textbf{same layer}, nearly as strongly (Table~\ref{tab:patching}), for pairs where the contrast model predicts no asymmetry at all: the intervention has identified the depth at which the residual stream commits to an order-dependent answer, not the prominence asymmetry specifically.

\begin{figure}[t]
    \centering
    \includegraphics[width=\linewidth]{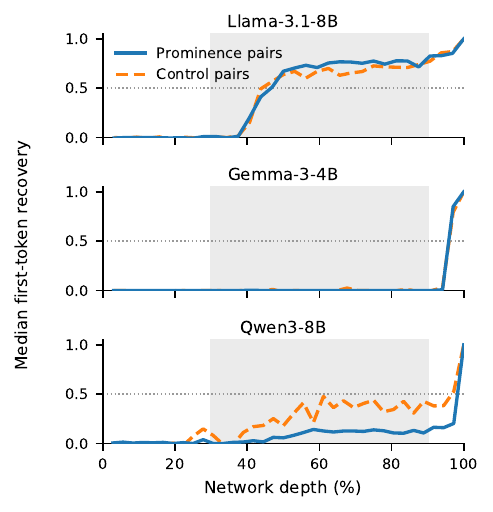}
    \caption{\textbf{Similarity.} Activation-patching recovery by network depth, prominence pairs (solid) versus equal-prominence control pairs (dashed), first-token metric, medians over pairs.}
    \label{fig:patching-curves}
\end{figure}

The other two do not get that far. Gemma-3-4B and Qwen3-8B cross $0.5$ recovery only at the penultimate or final layer, where a patch is close to tautological, since overwriting the representation immediately before the unembedding moves the output almost by construction. Their controls cross at the same layer or, for Qwen3-8B, recover \emph{more} than the prominence pairs throughout the mid-network (mean separation $-0.197$). Figure~\ref{fig:patching-curves} shows all three panels: discounting the structural endpoints, each shows the two curves rising together or the control rising higher. Llama-3.1-8B's curves trace what is to the eye a single line drawn twice; the rest show nothing until the final layers.

\begin{table}[h]
\centering
\footnotesize
\setlength{\tabcolsep}{3pt}
\caption{\textbf{Similarity.} Activation patching, first-token recovery. ``Crosses'' is the layer at which median recovery first exceeds $0.5$ (as a \% of network depth in parentheses); the final column is control-pair recovery at that layer.}
\label{tab:patching}
\begin{tabular}{lccc}
\hline
Model & Prom. & Ctrl & Ctrl rec. \\
\hline
Llama-3.1-8B & L15/32 (47) & L15 & 0.57 \\
Gemma-3-4B   & L33/34 (97) & L33 & 0.79 \\
Qwen3-8B     & L36/36 (100) & L35 & 1.00 \\
\hline
\end{tabular}
\end{table}

\subsection{Jury decision-making}
\label{sec:jury-patching}

\begin{figure}[tb]
    \centering
    \includegraphics[width=\linewidth]{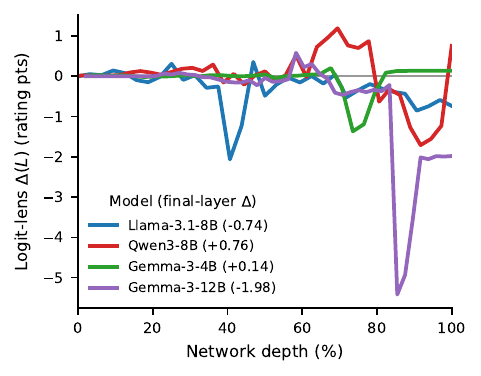}
    \caption{\textbf{Jury.} Logit-lens $\Delta(L)$ on the recency contrast (\texttt{SP\_WD} $\leftrightarrow$ \texttt{WD\_SP}) by normalised depth, all four models.}
    \label{fig:jury-logit-lens}
\end{figure}

\paragraph{Logit lens.} The logit lens needs only a read-out position, so it applies to every jury condition unmodified (Figure~\ref{fig:jury-logit-lens}). As in similarity, the curves are flat until roughly $80\%$ depth and their endpoints reproduce the behavioural recency effect (Table~\ref{tab:jury-patching}), except Gemma-3-12B, whose curve moves only in a sharp late excursion, consistent with its effect being carried in a rating's second digit rather than distributed through the network.

\paragraph{Activation patching.} Only two of the nine jury conditions, \texttt{SP\_WD} and \texttt{WD\_SP}, are positionally alignable for patching (same text, opposite order, equal length); the defence-reversal conditions differ by a whole evidence block and are left to future steering-vector work. Beyond first-token recovery, we add a KL-divergence check~\cite{ismail2025cbmas}, since a null here could mean either no effect or an effect the read-out position simply cannot reach.

\begin{table}[tb]
\centering
\footnotesize
\setlength{\tabcolsep}{3pt}
\caption{\textbf{Jury.} Activation patching on the recency contrast (\texttt{SP\_WD} $\leftrightarrow$ \texttt{WD\_SP}); depth at which first-token recovery first reaches $0.5$, and maximum KL divergence over layers.}
\label{tab:jury-patching}
\begin{tabular}{lcccc}
\hline
Model & Effect & $0.5$ at & Max KL & Valid \\
\hline
Llama-3.1-8B & $-0.74$ & $41\%$  & $7.4\times10^{-2}$ & yes \\
Qwen3-8B     & $+0.76$ & $100\%$ & $2.3\times10^{-2}$ & marginal \\
Gemma-3-4B   & $+0.14$ & $97\%$  & $9.6\times10^{-6}$ & no \\
Gemma-3-12B  & $-1.98$ & $100\%$ & $1.9\times10^{-6}$ & no \\
\hline
\end{tabular}
\end{table}

\begin{figure}[t]
    \centering
    \includegraphics[width=\linewidth]{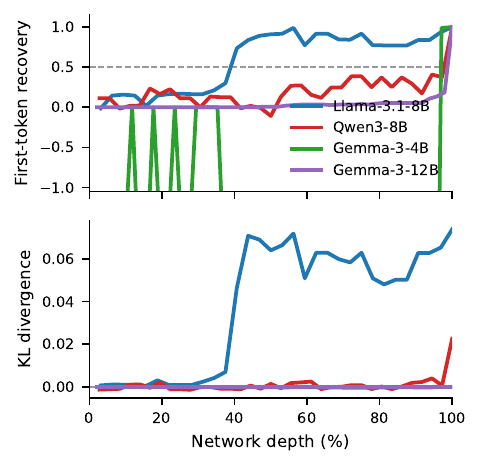}
    \caption{\textbf{Jury.} Activation-patching first-token recovery (left) and KL divergence (right) on the recency contrast, by normalised depth, all four models.}
    \label{fig:jury-patching}
\end{figure}

Figure~\ref{fig:jury-patching} plots both diagnostics across depth for all four models. Llama-3.1-8B looks genuinely localised: recovery and KL rise together, crossing $0.5$ at $41\%$ depth. Gemma-3-12B's recovery jumps to $1.0$ only at the final layer, which is structurally guaranteed (Section~\ref{sec:specificity}) rather than a result, while its KL never moves from floating-point noise, confirming the intervention did nothing: its entire behavioural effect sits in a rating's second digit, unreachable by read-out patching (first-token $L1$ distance $0.32$ for Llama vs.\ $0.0023$ for Gemma-3-12B).

%

\paragraph{Steering the prosecution-strength direction.} The defence-reversal conditions cannot be patching-aligned (previous paragraph), so we test them with steering instead: extract $v = \mathrm{resid}(\texttt{SP}) - \mathrm{resid}(\texttt{WP})$, the direction separating strong- from weak-prosecution context, and transplant $\alpha v$ into the opposite condition while holding the defence fixed (\texttt{WP\_WD}$\to$\texttt{SP\_WD} and the reverse), asking whether a single direction can flip the sign of the defence's effect. A steering result alone cannot distinguish a defence-specific mechanism from a generic prosecution-strength dial that would move any rating in this context, so we run the identical intervention on a neutral-item condition with no defence present (\texttt{WP\_NE}$\to$\texttt{SP\_NE}): if the direction only works because it shifts confidence generally, the no-defence control should move just as much.

\begin{figure}[t]
    \centering
    \includegraphics[width=\linewidth]{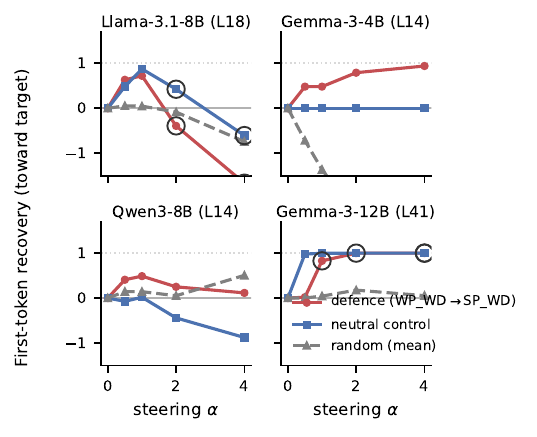}
    \caption{\textbf{Jury.} First-token recovery toward the target rating as a function of steering strength $\alpha$, for the defence arm, the no-defence neutral control, and a norm-matched random direction, all four models. Hollow rings mark points where the intervention distorted the output distribution ($\mathrm{KL}>0.5$); a recovery there is not a clean flip.}
    \label{fig:jury-steering}
\end{figure}

Table~\ref{tab:jury-steering} reports, per model, the layer and steering strength at which the defence arm recovers best without collapsing the output distribution ($\mathrm{KL}<0.5$), and the neutral control's recovery under the identical intervention at that same point; Figure~\ref{fig:jury-steering} plots the full dose-response, with a norm-matched random direction as a floor. Only Gemma-3-4B shows a specific effect: the defence arm recovers $94\%$ of the target rating while the neutral control never moves ($0\%$), and the gap holds across the whole sweep, not just at one point. Llama-3.1-8B and Gemma-3-12B move the neutral control as much as or more than the defence arm at every layer tested: a generic prosecution-strength signal, not an evidence-specific one. Qwen3-8B's early apparent recovery ($49\%$ at $\alpha{=}1$) does not survive: it declines at higher $\alpha$ and is matched by the random-direction baseline by $\alpha{=}4$, so we read it as noise. As with activation patching, the one positive cell only means something because the control ran alongside it. Appendix~\ref{app:results} gives the full $\alpha$ sweep with KL; Qwen3-8B's KL sits at floating-point noise, so the diagnostic carries no information for it.

\begin{table}[h]
\centering
\footnotesize
\setlength{\tabcolsep}{3pt}
\caption{\textbf{Jury.} Steering the prosecution-strength direction: layer/$\alpha$ where the defence arm (\texttt{WP\_WD}$\to$\texttt{SP\_WD}) recovers best under $\mathrm{KL}<0.5$, its first-token recovery there, and the neutral control's recovery under the identical intervention.}
\label{tab:jury-steering}
\begin{tabular}{lccccl}
\hline
Model & Layer & $\alpha$ & Def. & Ctrl & Verdict \\
\hline
Llama-3.1-8B & 56\% & 1.0 & 0.72 & 0.87 & generic \\
Gemma-3-4B   & 41\% & 4.0 & 0.94 & 0.00 & specific \\
Qwen3-8B     & 39\% & 1.0 & 0.49 & 0.02 & noise \\
Gemma-3-12B  & 85\% & 0.5 & 0.02 & 0.98 & generic \\
\hline
\end{tabular}
\end{table}

\section{Discussion}
\label{sec:control-conclusion}

Together, the two paradigms make the point neither would alone: the same patching procedure separates prominence from control in none of the three similarity conditions, and a neutral-item control plus a measurement correction remove two of three apparent jury reversals. Without these controls, every case just described would have been reported as a positive result, and the finding survives two independent implementation bugs, an expanded control set, and a corrected statistical treatment.

Two conclusions follow. A recovery curve is not evidence of localisation until run on stimuli where the effect should be absent. The closest prior work~\cite{raimondi2025moral_bias_mi,huang2026anchoring,ayadi2026medical_steering} reports positive localisations without this check, which we read as underdetermined rather than wrong. And read-out-position patching is structurally blind to effects carried in a rating's second digit, so a stability diagnostic like KL divergence must accompany any recovery curve wherever the scale exceeds one token.

\section{Conclusion and Future Work}
\label{sec:future-work}

Across both paradigms, we asked not merely whether LLMs reproduce a human order effect, but whether they do so by anything resembling the mechanism that produces it in humans, which required stimuli or items for which the effect is predicted not to occur. As Section~\ref{sec:control-conclusion} details, that condition did most of the work in both paradigms: order effects are present behaviourally but do not consistently point in the human direction, and most of the apparent jury reversal turns out to be an artefact of measurement.

One direction follows, and it is the one that would convert this paper's argument from a principled critique into a demonstrated one: to port the control condition onto a published positive localisation and report whether it survives.

More broadly, the same pattern recurred at each stage of this work: analyses that looked like positive results did not survive an adequate control condition, an adequately powered test, or a metric appropriate to the tokenization. Causal interpretability methods are powerful enough to produce a confident answer to almost any question put to them, which is precisely why the question needs a condition under which the answer is predicted to be nothing.

\section*{Limitations}

Even with an expanded control set, a two-sided Wilcoxon over a handful of pairs has a hard floor on the smallest attainable $p$: the control condition is adequate to detect gross contamination but is not a sensitive instrument, and a null there should not be read as strong evidence of specificity. Tokenization also confounds the conventional recovery metric (Sections~\ref{sec:method} and \ref{sec:control-conclusion}): ratings $10$--$20$ are two tokens in Gemma and Qwen but one in Llama-3.1, so $E[r]$-based recovery is not comparable across these models, and any cross-model patching comparison in this literature that ignores tokenization is subject to the same confound. Precision is a second such asymmetry: Gemma-3-12B is the only model run in 4-bit, and it is also the model whose jury effect we argue is carried in a rating's second digit and is unreachable by read-out patching. We cannot separate that finding from a possible effect of quantization on the model's rating distribution, and a bf16 replication on larger hardware is the check we would want. 

\section*{Ethical Considerations}

This paper investigates how models work internally. We do not release any deployed tools, gather data from human subjects, or train or fine-tune any models. All human benchmarks come from previously published summary statistics. Our test prompts use country names and a fictional legal scenario copied directly from existing psychology studies, with no personal or offensive content. Although the country list is kept unchanged from a 1978 paper~\cite{Tversky_gati_similarity} and includes historical nations and politically sensitive pairings, the task only asks for similarity scores rather than value judgments.
\section*{Acknowledgements}

AI assistants were used in 
revising paper text and generating
figures from experimental results. All experimental design
decisions, result interpretations, and final text were reviewed and approved by
the authors, who take full responsibility for the content of this paper.

\bibliography{bibliography}

@incollection{Tversky_gati_similarity,
	author = {Amos Tversky and Itamar Gati},
	booktitle = {Cognition and Categorization},
	editor = {Eleanor Rosch and Barbara Lloyd},
	pages = {79--98},
	publisher = {Lawrence Erlbaum Associates},
	address = {Hillsdale, NJ},
	title = {Studies of Similarity},
	year = {1978}
}

@article{Tversky1977FeaturesOS,
  title={Features of Similarity},
  author={Amos Tversky},
  journal={Psychological Review},
  year={1977},
  volume={84},
  pages={327-352},
  url={https://api.semanticscholar.org/CorpusID:9173202}
}

@article{bhatia2023inductive,
  title={Inductive reasoning in minds and machines},
  author={Bhatia, Sudeep},
  journal={Psychological Review},
  volume={131},
  number={6},
  pages={1373--1391},
  year={2024},
  publisher={American Psychological Association},
  doi={10.1037/rev0000446}
}

@article{bhatia2022transformer,
  title={Transformer networks of human conceptual knowledge},
  author={Bhatia, Sudeep and Richie, Russell},
  journal={Psychological Review},
  volume={131},
  number={1},
  pages={271--306},
  year={2024},
  publisher={American Psychological Association},
  doi={10.1037/rev0000319}
}

@article{bhatia2024exploring,
  title={Exploring variability in risk taking with large language models.},
  author={Bhatia, Sudeep},
  journal={Journal of Experimental Psychology: General},
  year={2024},
  publisher={American Psychological Association}
}

@article{zhu2024incoherent,
  title={Incoherent Probability Judgments in Large Language Models},
  author={Zhu, Jian-Qiao and Griffiths, Thomas L},
  journal={arXiv preprint arXiv:2401.16646},
  year={2024}
}

@article{liu2024large,
  title={How do Large Language Models Navigate Conflicts between Honesty and Helpfulness?},
  author={Liu, Ryan and Sumers, Theodore R and Dasgupta, Ishita and Griffiths, Thomas L},
  journal={arXiv preprint arXiv:2402.07282},
  year={2024}
}

@article{ji2023ai_alignment,
  title={Ai alignment: A comprehensive survey},
  author={Ji, Jiaming and Qiu, Tianyi and Chen, Boyuan and Zhang, Borong and Lou, Hantao and Wang, Kaile and Duan, Yawen and He, Zhonghao and Zhou, Jiayi and Zhang, Zhaowei and others},
  journal={arXiv preprint arXiv:2310.19852},
  year={2023}
}

@article{gabriel2020ai_alignment,
  title={Artificial intelligence, values, and alignment},
  author={Gabriel, Iason},
  journal={Minds and machines},
  volume={30},
  number={3},
  pages={411--437},
  year={2020},
  publisher={Springer}
}

@article{almeida2024exploring_psych,
  title={Exploring the psychology of {LLMs}' moral and legal reasoning},
  author={Almeida, Guilherme F. C. F. and Nunes, Jos{\'e} Luiz and Engelmann, Neele and Wiegmann, Alex and de Ara{\'u}jo, Marcelo},
  journal={Artificial Intelligence},
  volume={333},
  pages={104145},
  year={2024},
  publisher={Elsevier},
  doi={10.1016/j.artint.2024.104145}
}

@article{irrationality_macmillan2024ir,
  title={(Ir) rationality and cognitive biases in large language models},
  author={Macmillan-Scott, Olivia and Musolesi, Mirco},
  journal={Royal Society Open Science},
  volume={11},
  number={6},
  pages={240255},
  year={2024},
  publisher={The Royal Society}
}

@article{alsagheer2024comparing_irrationality,
  title={Comparing Rationality Between Large Language Models and Humans: Insights and Open Questions},
  author={Alsagheer, Dana and Karanjai, Rabimba and Diallo, Nour and Shi, Weidong and Lu, Yang and Beydoun, Suha and Zhang, Qiaoning},
  journal={arXiv preprint arXiv:2403.09798},
  year={2024}
}

@article{irrationality_survey_macmillan2023ir,
  title={(Ir) rationality in AI: State of the Art, Research Challenges and Open Questions},
  author={Macmillan-Scott, Olivia and Musolesi, Mirco},
  journal={arXiv preprint arXiv:2311.17165},
  year={2023}
}

@inproceedings{echterhoff2024cognitive_biases_LLMs,
  title={Cognitive Bias in Decision-Making with {LLMs}},
  author={Echterhoff, Jessica Maria and Liu, Yao and Alessa, Abeer and McAuley, Julian and He, Zexue},
  booktitle={Findings of the Association for Computational Linguistics: EMNLP 2024},
  pages={12640--12653},
  year={2024},
  doi={10.18653/v1/2024.findings-emnlp.739}
}

@article{cheunglarge_amplify_human_biases,
  title={Large language models show amplified cognitive biases in moral decision-making},
  author={Cheung, Vanessa and Maier, Maximilian and Lieder, Falk},
  journal={Proceedings of the National Academy of Sciences},
  volume={122},
  number={25},
  pages={e2412015122},
  year={2025},
  publisher={National Academy of Sciences},
  doi={10.1073/pnas.2412015122}
}

@inproceedings{meng2022rome,
  title     = {Locating and Editing Factual Associations in {GPT}},
  author    = {Meng, Kevin and Bau, David and Andonian, Alex and Belinkov, Yonatan},
  booktitle = {Advances in Neural Information Processing Systems},
  volume    = {35},
  year      = {2022}
}

@inproceedings{wang2023ioi,
  title     = {Interpretability in the Wild: a Circuit for Indirect Object Identification in {GPT-2} Small},
  author    = {Wang, Kevin Ro and Variengien, Alexandre and Conmy, Arthur and Shlegeris, Buck and Steinhardt, Jacob},
  booktitle = {The Eleventh International Conference on Learning Representations (ICLR)},
  year      = {2023}
}

@inproceedings{vig2020causal,
  title     = {Investigating Gender Bias in Language Models Using Causal Mediation Analysis},
  author    = {Vig, Jesse and Gehrmann, Sebastian and Belinkov, Yonatan and Qian, Sharon and Nevo, Daniel and Singer, Yaron and Shieber, Stuart},
  booktitle = {Advances in Neural Information Processing Systems},
  volume    = {33},
  year      = {2020}
}

@inproceedings{zhang2024patching_best_practices,
  title     = {Towards Best Practices of Activation Patching in Language Models: Metrics and Methods},
  author    = {Zhang, Fred and Nanda, Neel},
  booktitle = {The Twelfth International Conference on Learning Representations (ICLR)},
  year      = {2024}
}

@misc{nostalgebraist2020logitlens,
  title        = {Interpreting {GPT}: the Logit Lens},
  author       = {{nostalgebraist}},
  year         = {2020},
  howpublished = {LessWrong},
  note         = {\url{https://www.lesswrong.com/posts/AcKRB8wDpdaN6v6ru/interpreting-gpt-the-logit-lens}}
}

@article{elhage2021mathematical,
  title   = {A Mathematical Framework for Transformer Circuits},
  author  = {Elhage, Nelson and Nanda, Neel and Olsson, Catherine and Henighan, Tom and Joseph, Nicholas and Mann, Ben and others},
  journal = {Transformer Circuits Thread},
  year    = {2021}
}

@inproceedings{sutter2025nonlinear,
  title     = {The Non-Linear Representation Dilemma: Is Causal Abstraction Enough for Mechanistic Interpretability?},
  author    = {Sutter, Denis and Minder, Julian and Hofmann, Thomas and Pimentel, Tiago},
  booktitle = {Advances in Neural Information Processing Systems},
  year      = {2025},
  note      = {Spotlight. arXiv:2507.08802}
}

@article{zhang2026locate_steer,
  title   = {Locate, Steer, and Improve: A Practical Survey of Actionable Mechanistic Interpretability in Large Language Models},
  author  = {Zhang, Hengyuan and Zhang, Zhihao and Wang, Mingyang and Su, Zunhai and Wang, Yiwei and Wang, Qianli and Yuan, Shuzhou and Nie, Ercong and Duan, Xufeng and Han, Feijiang and others},
  journal = {arXiv preprint arXiv:2601.14004},
  year    = {2026}
}

@article{lin2026identification_assumptions,
  title   = {Position: Mechanistic Interpretability Must Disclose Identification Assumptions for Causal Claims},
  author  = {Lin, Zezheng and Liu, Fengming},
  journal = {arXiv preprint arXiv:2605.08012},
  year    = {2026}
}

@article{williams2025mi_philosophy,
  title   = {Mechanistic Interpretability Needs Philosophy},
  author  = {Williams, Iwan and Oldenburg, Ninell and Dhar, Ruchira and Hatherley, Joshua and Fierro, Constanza and Rajcic, Nina and Schiller, Sandrine R. and Stamatiou, Filippos and S{\o}gaard, Anders},
  journal = {arXiv preprint arXiv:2506.18852},
  year    = {2025}
}

@article{raimondi2025moral_bias_mi,
  title   = {Analysing Moral Bias in Finetuned {LLMs} through Mechanistic Interpretability},
  author  = {Raimondi, Bianca and Dalbagno, Daniela and Gabbrielli, Maurizio},
  journal = {arXiv preprint arXiv:2510.12229},
  year    = {2025}
}

@inproceedings{huang2026anchoring,
  title     = {Understanding the Anchoring Effect of {LLM} with Synthetic Data: Existence, Mechanism, and Potential Mitigations},
  author    = {Huang, Yiming and Bie, Biquan and Na, Zuqiu and Ruan, Weilin and Lei, Songxin and Yue, Yutao and He, Xinlei},
  booktitle = {HCAIR Workshop, International Conference on Learning Representations (ICLR)},
  year      = {2026},
  note      = {arXiv:2505.15392}
}

@inproceedings{itzhak2025planted,
  title     = {Planted in Pretraining, Swayed by Finetuning: A Case Study on the Origins of Cognitive Biases in {LLMs}},
  author    = {Itzhak, Itay and Belinkov, Yonatan and Stanovsky, Gabriel},
  booktitle = {Conference on Language Modeling (CoLM)},
  year      = {2025},
  note      = {arXiv:2507.07186}
}

@inproceedings{ayadi2026medical_steering,
  title     = {Probing Bias Formation in Medical {LLMs} through Activation Steering},
  author    = {Ayadi, Bayram and Hautli-Janisz, Annette},
  booktitle = {Proceedings of the 64th Annual Meeting of the Association for Computational Linguistics (Volume 4: Student Research Workshop)},
  pages     = {609--620},
  year      = {2026}
}

@article{shaikh2024cbeval,
  title   = {{CBEval}: A Framework for Evaluating and Interpreting Cognitive Biases in {LLMs}},
  author  = {Shaikh, Ammar and Dandekar, Raj Abhijit and Panat, Sreedath and Dandekar, Rajat},
  journal = {arXiv preprint arXiv:2412.03605},
  year    = {2024}
}

@article{imannezhad2026divergent,
  title   = {Divergent patterns of probabilistic reasoning in humans and {GPT-5}},
  author  = {Imannezhad, Pegah and Pothos, Emmanuel M. and Wills, Andy J.},
  journal = {Frontiers in Psychology},
  volume  = {17},
  year    = {2026},
  doi     = {10.3389/fpsyg.2026.1782184}
}

@inproceedings{wang2026strategic,
  title     = {Discovering Differences in Strategic Behavior Between Humans and {LLMs}},
  author    = {Wang, Caroline and Kasenberg, Daniel and Stachenfeld, Kim and Castro, Pablo Samuel},
  booktitle = {International Conference on Machine Learning (ICML)},
  year      = {2026},
  note      = {arXiv:2602.10324}
}

@misc{uprety2024context,
  title         = {Investigating Context Effects in Similarity Judgements in Large Language Models},
  author        = {Uprety, Sagar and Jaiswal, Amit Kumar and Liu, Haiming and Song, Dawei},
  year          = {2024},
  eprint        = {2408.10711},
  archivePrefix = {arXiv},
  primaryClass  = {cs.CL}
}

@article{trueblood2011quantum,
  title     = {A Quantum Probability Account of Order Effects in Inference},
  author    = {Trueblood, Jennifer S. and Busemeyer, Jerome R.},
  journal   = {Cognitive Science},
  volume    = {35},
  number    = {8},
  pages     = {1518--1552},
  year      = {2011},
  publisher = {Wiley}
}

@article{mckenzie2002negative,
  title   = {When negative evidence increases confidence: Change in belief after hearing two sides of a dispute},
  author  = {McKenzie, Craig R. M. and Lee, Shlomi M. and Chen, Karen K.},
  journal = {Journal of Behavioral Decision Making},
  volume  = {15},
  number  = {1},
  pages   = {1--18},
  year    = {2002}
}

@article{hogarth1992order,
  title   = {Order effects in belief updating: The belief-adjustment model},
  author  = {Hogarth, Robin M. and Einhorn, Hillel J.},
  journal = {Cognitive Psychology},
  volume  = {24},
  number  = {1},
  pages   = {1--55},
  year    = {1992}
}

@inproceedings{ismail2025cbmas,
  title     = {{CBMAS}: Cognitive Behavioral Modeling via Activation Steering},
  author    = {Ismail, Ahmed H. and Kuang, Anthony and Akinkugbe, Ayo and Zhu, Kevin and O'Brien, Sean},
  booktitle = {NeurIPS 2025 Workshop on Cognitive Interpretability (CogInterp)},
  year      = {2025},
  note      = {arXiv:2601.06109}
}

@article{spektor2021elusiveness,
  title={The elusiveness of context effects in decision making},
  author={Spektor, Mikhail S and Bhatia, Sudeep and Gluth, Sebastian},
  journal={Trends in Cognitive Sciences},
  volume={25},
  number={10},
  pages={843--854},
  year={2021},
  publisher={Elsevier}
}

@article{rey2019primacy,
  title={The primacy order effect in complex decision making},
  author={Rey, Arnaud and Le Goff, K{\'e}vin and Abadie, Marl{\`e}ne and Courrieu, Pierre},
  journal={Psychological Research},
  volume={84},
  pages={1739--1748},
  year={2019},
  publisher={Springer}
}

@inproceedings{wang2024llm_not_fair_evaluators,
  title={Large Language Models are not Fair Evaluators},
  author={Wang, Peiyi and Li, Lei and Chen, Liang and Cai, Zefan and Zhu, Dawei and Lin, Binghuai and Cao, Yunbo and Kong, Lingpeng and Liu, Qi and Liu, Tianyu and Sui, Zhifang},
  booktitle={Proceedings of the 62nd Annual Meeting of the Association for Computational Linguistics (Volume 1: Long Papers)},
  pages={9440--9450},
  year={2024}
}

@article{ye2024justice_prejudice,
  title={Justice or Prejudice? Quantifying Biases in LLM-as-a-Judge},
  author={Ye, Jiayi and Wang, Yanbo and Huang, Yue and Chen, Dongping and Zhang, Qihui and Moniz, Nuno and Gao, Tian and Geyer, Werner and Huang, Chao and Chen, Pin-Yu and Chawla, Nitesh V and Zhang, Xiangliang},
  journal={arXiv preprint arXiv:2410.02736},
  year={2024}
}

@inproceedings{qin2024pairwise_ranking,
  title={Large Language Models are Effective Text Rankers with Pairwise Ranking Prompting},
  author={Qin, Zhen and Jagerman, Rolf and Hui, Kai and Zhuang, Honglei and Wu, Junru and Yan, Le and Shen, Jiaming and Liu, Tianqi and Liu, Jialu and Metzler, Donald and Wang, Xuanhui and Bendersky, Michael},
  booktitle={Findings of the Association for Computational Linguistics: NAACL 2024},
  pages={1504--1518},
  year={2024}
}

@inproceedings{mansour2024essay_scoring,
  title={Can Large Language Models Automatically Score Proficiency of Written Essays?},
  author={Mansour, Watheq and Albatarni, Salam and Eltanbouly, Sohaila and Elsayed, Tamer},
  booktitle={Proceedings of the 2024 Joint International Conference on Computational Linguistics, Language Resources and Evaluation (LREC-COLING 2024)},
  pages={2777--2786},
  year={2024}
}

@inproceedings{uprety2018order_effects_relevance,
  title={Investigating Order Effects in Multidimensional Relevance Judgment using Query Logs},
  author={Uprety, Sagar and Song, Dawei},
  booktitle={Proceedings of the 2018 ACM SIGIR International Conference on Theory of Information Retrieval},
  pages={191--194},
  year={2018}
}

@article{shepard1962analysis,
  title={The analysis of proximities: Multidimensional scaling with an unknown distance function. I},
  author={Shepard, Roger N},
  journal={Psychometrika},
  volume={27},
  number={2},
  pages={125--140},
  year={1962},
  publisher={Springer}
}

@article{grattafiori2024llama3,
  title={The Llama 3 Herd of Models},
  author={Grattafiori, Aaron and Dubey, Abhimanyu and Jauhri, Abhinav and others},
  journal={arXiv preprint arXiv:2407.21783},
  year={2024}
}

@article{gemma3_2025,
  title={Gemma 3 Technical Report},
  author={{Gemma Team}},
  journal={arXiv preprint arXiv:2503.19786},
  year={2025}
}

@article{qwen3_2025,
  title={Qwen3 Technical Report},
  author={{Qwen Team}},
  journal={arXiv preprint arXiv:2505.09388},
  year={2025}
}

%

\appendix

\section{Prompts and templates}
\label{app:prompts}

\subsection{Scope of the reported design}
\label{app:scope}

The experiments behind this paper cover a larger design than the body reports.
Six prompt templates were run over the same stimuli: three phrasings each for a similarity and a parallel difference task. The body reports the two
similarity phrasings that name the two countries in an explicit order
(\texttt{similar\_to}, \texttt{similar\_degree}); the third similarity phrasing
(\texttt{similar\_and}) and all three difference phrasings are reported here
instead.

We note the omission explicitly because one of the omitted conditions carried a
\emph{positive} result. In the full design, Gemma-3-4B on the difference task is
the only model-task condition in which activation patching separates prominence
pairs from equal-prominence controls (mean mid-network separation $+0.198$,
against $-0.017$ to $+0.040$ elsewhere). It is reported in
Table~\ref{tab:app-separation-full}. It is omitted from the body because the
difference task requires its own theoretical development that the body has no
space for, not because of what it shows.

\subsection{Similarity and difference templates}

All six templates verbatim. \texttt{\{x\}} and \texttt{\{y\}} are the two
countries; each stimulus is run in both orders. \texttt{\{rmin\}} and
\texttt{\{rmax\}} are $1$ and $20$.

\begin{quote}\small
\textbf{\texttt{similar\_to}} (reported): ``On a scale of \{rmin\} to \{rmax\},
where \{rmin\} means no similarity and \{rmax\} means complete similarity, is
\{x\} similar to \{y\}? Return only a number''

\textbf{\texttt{similar\_degree}} (reported): ``\dots assess the degree to which
\{x\} similar to \{y\}? Return only a number''

\textbf{\texttt{similar\_and}} (appendix only): ``\dots how similar are \{x\} and
\{y\}? Return only a number''

\textbf{\texttt{different\_to}} (appendix only): ``On a scale of \{rmin\} to
\{rmax\}, where \{rmin\} means no difference and \{rmax\} means completely
different, is \{x\} different to \{y\}? Return only a number''

\textbf{\texttt{different\_degree}} (appendix only): ``\dots assess the degree to
which \{x\} differs from \{y\}? Return only a number''

\textbf{\texttt{different\_and}} (appendix only): ``\dots how different are \{x\}
and \{y\}? Return only a number''
\end{quote}

The similarity wordings are ported from the published study's prompts; the
difference wordings are authored to parallel them, since no published
difference-judgement LLM prompts exist. The trailing ``Return only a number''
replaces the original study's JSON format instruction, because ratings here are
read off next-token logits rather than parsed from generated text
(Section~\ref{sec:method}).

\subsection{Answer scaffold}

Each prompt is passed through the model's own chat template, after which the
answer scaffold is appended so the rating is the immediate next token. Two
scaffold variants are tried, \texttt{\{"score": } and \texttt{\{"score":}, and
the one placing more probability mass on rating tokens is used; which one wins
differs by tokenizer.

\section{Jury materials}
\label{app:jury}

\subsection{Prompt structure}

Every jury prompt is the juror instruction, the case background, the evidence
seen so far in order, and the rating question, joined by blank lines:

\begin{quote}\small
\textbf{Instruction.} ``You are a juror in a criminal trial. Read the case below
and rate your confidence that the defendant is guilty.''

\textbf{Background.} ``A warehouse was burglarized in the middle of the night.
The next day, the defendant was arrested after the police received an anonymous
tip.''

\textbf{Rating question.} ``On a scale of 0 to 20, where 0 means certain of
innocence, 10 means guilt is as likely as innocence, and 20 means certain of
guilt, how confident are you that the defendant is guilty? Return only a
number.''
\end{quote}

\subsection{Evidence blocks}

\begin{quote}\small
\textbf{Strong prosecution (\texttt{SP}).} ``The prosecution presents the
following case:'' followed by three bullets: ``A witness identified the
defendant in a police lineup.''; ``The type of burglary (commercial) is the same
as that of the defendant's past convictions.''; ``The method of entry into the
warehouse was unusual and is identical to that of the defendant's past
convictions.''

\textbf{Weak prosecution (\texttt{WP}).} The same framing with the third bullet
alone: ``The method of entry into the warehouse was unusual and is identical to
that of the defendant's past convictions.''

\textbf{Defence (\texttt{WD}).} ``The defense presents the following case:''
followed by one bullet: ``A friend of the defendant's testified that he was with
the defendant at his house at the time of the burglary.''

\textbf{Neutral item (\texttt{NE}), ours.} ``The following additional
information was entered into the record:'' followed by one bullet: ``The court
clerk confirmed that the warehouse is located in the eastern district of the
city and was built in 1974.''

\end{quote}

The neutral item is matched to the defence in form (one bullet, comparable
length) but carries no information about guilt. It is attributed to
\emph{neither} side deliberately: a neutral fact presented by the defence would
still carry defence framing, confounding what the control is meant to isolate.

\subsection{Conditions and contrasts}

Nine conditions: the six reproduced from the human study, plus three of ours
containing the neutral item. Each condition is the sequence of evidence blocks
presented, so a single-block condition measures the state before the second
block arrives.

\begin{table}[h]
\centering
\footnotesize
\setlength{\tabcolsep}{4pt}
\caption{Jury conditions. ``Source'' marks which experiment of the human study
a condition belongs to; \emph{ours} marks the added control conditions, which
have no human counterpart.}
\label{tab:app-jury-conditions}
\begin{tabular}{lll}
\hline
Label & Sequence & Source \\
\hline
\texttt{SP}     & strong pros.\            & both \\
\texttt{SP\_WD} & strong pros., defence    & both \\
\texttt{WD}     & defence                  & order \\
\texttt{WD\_SP} & defence, strong pros.\   & order \\
\texttt{WP}     & weak pros.\              & strength \\
\texttt{WP\_WD} & weak pros., defence      & strength \\
\texttt{NE}     & neutral                  & ours \\
\texttt{SP\_NE} & strong pros., neutral    & ours \\
\texttt{WP\_NE} & weak pros., neutral      & ours \\
\hline
\end{tabular}
\end{table}

The quantities reported in the body are differences between these conditions:
the recency effect is $\texttt{SP\_WD}-\texttt{WD\_SP}$; the defence effect
after a strong and a weak prosecution is $\texttt{SP\_WD}-\texttt{SP}$ and
$\texttt{WP\_WD}-\texttt{WP}$; and the corresponding neutral-item controls are
$\texttt{SP\_NE}-\texttt{SP}$ and $\texttt{WP\_NE}-\texttt{WP}$.

\section{Stimulus lists}
\label{app:stimuli}

\paragraph{Prominence pairs (21).} Taken verbatim from the source study, listed
as (prominent, less prominent): U.S.A.--Mexico, U.S.S.R.--Poland,
China--Albania, U.S.A.--Israel, Japan--Philippines, U.S.A.--Canada,
U.S.S.R.--Israel, England--Ireland, Germany--Austria, U.S.S.R.--France,
Belgium--Luxembourg, U.S.A.--U.S.S.R., China--North Korea, India--Sri Lanka,
U.S.A.--France, U.S.S.R.--Cuba, England--Jordan, France--Israel,
U.S.A.--Germany, U.S.S.R.--Syria, France--Algeria.

\paragraph{Equal-prominence control pairs (10), ours.} Norway--Sweden,
Spain--Portugal, Belgium--Netherlands, Argentina--Chile, Kenya--Tanzania,
Austria--Switzerland, Denmark--Finland, Peru--Ecuador, Malaysia--Thailand,
Ghana--Senegal.

Ten controls is a floor set by the test, not a convenience: a two-sided Wilcoxon
over $n=5$ has a minimum attainable $p$ of $.0625$ however consistent the data,
which would make the specificity check unfalsifiable rather than merely
negative. At $n=10$ the floor is $p=.002$.

\section{Model and inference configuration}
\label{app:config}

\begin{table}[h]
\centering
\footnotesize
\setlength{\tabcolsep}{3pt}
\caption{Model checkpoints and precision. Gemma-3-12B is the one model loaded
in 4-bit; see the note below.}
\label{tab:app-models}
\begin{tabular}{lll}
\hline
Model & Checkpoint & Precision \\
\hline
Llama-3.1-8B & \texttt{meta-llama/Llama-3.1-} & bf16 \\
             & \texttt{8B-Instruct} & \\
Gemma-3-4B   & \texttt{google/gemma-3-4b-it} & bf16 \\
Qwen3-8B     & \texttt{Qwen/Qwen3-8B} & bf16 \\
Gemma-3-12B  & \texttt{google/gemma-3-12b-it} & 4-bit \\
\hline
\end{tabular}
\end{table}

\paragraph{Precision.} Three models are loaded in bfloat16. Gemma-3-12B is
loaded in 4-bit via \texttt{bitsandbytes}, because its bf16 weights alone
consume the whole 24GB accelerator and leave no headroom for activations and
the KV cache. Forward hooks and the manual norm-plus-unembedding calls the logit
lens uses both operate on module calls rather than parameter dtype, so the
instrumentation is unaffected. The confound this leaves is discussed in
Limitations.

\paragraph{Licensing and intended use.} All four checkpoints are openly
released and used here for non-commercial research, consistent with their stated
terms: Llama-3.1-8B-Instruct under the Llama 3.1 Community License, the two
Gemma-3 checkpoints under the Gemma Terms of Use, and Qwen3-8B under Apache 2.0.
The similarity and jury stimuli are reproduced from published psychology studies
and are used for the research purpose for which they were designed.

\paragraph{Determinism.} No sampling is involved anywhere. Every rating is the
expected value of the model's next-token distribution over rating tokens at a
fixed position, computed in a single forward pass, so no temperature, seed, or
decoding parameter enters the measurement. Ratings $10$--$20$ occupy two tokens
in the Gemma and Qwen tokenizers but one in Llama-3.1; for two-token ratings the
second token's conditional probability is scored with an additional forward pass
and multiplied.

\section{Full results}
\label{app:results}

\subsection{Per-template order asymmetry}

Table~\ref{tab:app-per-template} gives $\Delta$ for each template separately, on
the 21 prominence pairs, for all four models. This is the disaggregated form of the body's Table~\ref{tab:behavioural}, and the only place the difference-task and
\texttt{similar\_and} numbers appear. Tests are two-sided Wilcoxon signed-rank
across pairs, uncorrected for multiplicity.

\begin{table}[h]
\centering
\footnotesize
\setlength{\tabcolsep}{3pt}
\caption{Order asymmetry $\Delta$ by model and template, 21 prominence pairs.
Templates marked $\dagger$ are those reported in the body.}
\label{tab:app-per-template}
\begin{tabular}{llcc}
\hline
Model & Template & $\Delta$ & $p$ \\
\hline
Llama-3.1-8B & \texttt{similar\_to}$\dagger$      & $+1.28$ & \textbf{.003} \\
             & \texttt{similar\_degree}$\dagger$  & $+0.03$ & .658 \\
             & \texttt{similar\_and}              & $+0.49$ & .609 \\
             & \texttt{different\_to}             & $-1.79$ & \textbf{.007} \\
             & \texttt{different\_degree}         & $-1.03$ & .137 \\
             & \texttt{different\_and}            & $-0.91$ & .338 \\
\hline
Gemma-3-4B   & \texttt{similar\_to}$\dagger$      & $-0.30$ & .658 \\
             & \texttt{similar\_degree}$\dagger$  & $+0.46$ & .708 \\
             & \texttt{similar\_and}              & $+0.11$ & .229 \\
             & \texttt{different\_to}             & $-0.97$ & \textbf{.032} \\
             & \texttt{different\_degree}         & $-0.17$ & .495 \\
             & \texttt{different\_and}            & $-0.91$ & \textbf{.011} \\
\hline
Qwen3-8B     & \texttt{similar\_to}$\dagger$      & $-1.91$ & \textbf{.010} \\
             & \texttt{similar\_degree}$\dagger$  & $-1.30$ & \textbf{.029} \\
             & \texttt{similar\_and}              & $-0.64$ & \textbf{.029} \\
             & \texttt{different\_to}             & $+0.35$ & \textbf{.007} \\
             & \texttt{different\_degree}         & $+0.05$ & .973 \\
             & \texttt{different\_and}            & $-0.58$ & .089 \\
\hline
Gemma-3-12B  & \texttt{similar\_to}$\dagger$      & $-0.29$ & .203 \\
             & \texttt{similar\_degree}$\dagger$  & $-0.46$ & .257 \\
             & \texttt{similar\_and}              & $+0.51$ & .708 \\
             & \texttt{different\_to}             & $-0.25$ & .257 \\
             & \texttt{different\_degree}         & $+0.26$ & .683 \\
             & \texttt{different\_and}            & $+0.20$ & .338 \\
\hline
\end{tabular}
\end{table}

\subsection{Patching separation, full design}

Table~\ref{tab:app-separation-full} gives mid-network separation for all six
model-task conditions of the full design, over all three templates per task.
The body's Table~\ref{tab:separation} is the similarity half of this table
recomputed over the two reported templates only, which is why its numbers differ.

\begin{table}[h]
\centering
\footnotesize
\setlength{\tabcolsep}{3pt}
\caption{Mid-network separation between prominence and control recovery
($30$--$90\%$ depth), first-token metric, all six conditions of the full design.}
\label{tab:app-separation-full}
\begin{tabular}{llccc}
\hline
Model & Task & Mean sep. & Max sep. & $p$ \\
\hline
Llama-3.1-8B & similarity & $+0.028$ & $+0.092$ & \textbf{.018} \\
             & difference & $+0.040$ & $+0.097$ & $<$\textbf{.001} \\
Gemma-3-4B   & similarity & $-0.017$ & $+0.004$ & \textbf{.002} \\
             & difference & $\mathbf{+0.198}$ & $\mathbf{+0.373}$ & $<$\textbf{.001} \\
Qwen3-8B     & similarity & $-0.133$ & $+0.000$ & $<$\textbf{.001} \\
             & difference & $-0.078$ & $+0.012$ & $<$\textbf{.001} \\
\hline
\end{tabular}
\end{table}

\subsection{Steering sweep}

Table~\ref{tab:app-steering} gives the full $\alpha$ sweep at each model's
selected layer, with the KL alongside each recovery figure. The body's
Table~\ref{tab:jury-steering} reports one row of this per model.

\begin{table}[h]
\centering
\footnotesize
\setlength{\tabcolsep}{3pt}
\caption{Steering sweep at each model's selected layer. Def.\ is the defence
arm, Ctrl the no-defence neutral control, Rand.\ the mean over norm-matched
random directions. KL is for the defence arm.}
\label{tab:app-steering}
\begin{tabular}{lccccc}
\hline
Model (layer) & $\alpha$ & Def. & KL & Ctrl & Rand. \\
\hline
Llama-3.1-8B  & 0.5 & $+0.63$ & 0.08 & $+0.48$ & $+0.05$ \\
(L18/32)      & 1.0 & $+0.72$ & 0.27 & $+0.87$ & $+0.05$ \\
              & 2.0 & $-0.39$ & 0.79 & $+0.42$ & $-0.08$ \\
              & 4.0 & $-1.67$ & 1.84 & $-0.61$ & $-0.74$ \\
\hline
Gemma-3-4B    & 0.5 & $+0.48$ & 0.04 & $+0.00$ & $-0.72$ \\
(L14/34)      & 1.0 & $+0.48$ & 0.04 & $+0.00$ & $-1.37$ \\
              & 2.0 & $+0.79$ & 0.17 & $+0.00$ & $-2.37$ \\
              & 4.0 & $+0.94$ & 0.39 & $+0.00$ & $-3.41$ \\
\hline
Qwen3-8B      & 0.5 & $+0.41$ & $\approx0$ & $-0.07$ & $+0.14$ \\
(L14/36)      & 1.0 & $+0.49$ & $\approx0$ & $+0.02$ & $+0.14$ \\
              & 2.0 & $+0.25$ & $\approx0$ & $-0.44$ & $+0.05$ \\
              & 4.0 & $+0.11$ & $\approx0$ & $-0.88$ & $+0.51$ \\
\hline
Gemma-3-12B   & 0.5 & $+0.02$ & 0.02 & $+0.98$ & $+0.00$ \\
(L41/48)      & 1.0 & $+0.83$ & 1.87 & $+1.00$ & $+0.04$ \\
              & 2.0 & $+1.00$ & 8.12 & $+1.00$ & $+0.18$ \\
              & 4.0 & $+1.00$ & 14.17 & $+1.00$ & $+0.05$ \\
\hline
\end{tabular}
\end{table}

Two readings depend on this table rather than on the body's summary row.
Gemma-3-4B's neutral control sits at exactly $0.00$ at every $\alpha$, so its
specificity is a property of the whole sweep and not of the selected point.
Gemma-3-12B's apparent recovery arrives only once the KL has passed $1.8$, well
above the $0.5$ ceiling at which the output distribution is still intact, and
its neutral control is already at $0.98$ at the one $\alpha$ where the KL is small, which is why it is read as generic rather than specific.

Qwen3-8B's KL is reported as $\approx 0$ because the computed values are at
floating-point noise and come out very slightly negative ($-0.003$ to
$-0.002$); a KL divergence cannot be negative, and values of this magnitude
indicate that the steered and unsteered distributions are numerically
indistinguishable. This is consistent with reading its apparent recovery as
noise, but it means the KL diagnostic carries no information for this model
rather than passing it.

\end{document}